%% file: arxiv.tex
\documentclass[10pt,twocolumn,letterpaper]{article}
\usepackage[pagenumbers]{cvpr}
\definecolor{cvprblue}{rgb}{0.21,0.49,0.74}
\usepackage[breaklinks,colorlinks,allcolors=cvprblue]{hyperref}
\usepackage{tikz}
\usepackage{capt-of}
\usetikzlibrary{arrows.meta, positioning, calc}
\title{Driving Through Wildfire Smoke: Closed-Loop Benchmarking and Failure Diagnosis of Vision-Language-Action Models for Autonomous Driving}

\author{
Parthib Roy \qquad Wesley Maia \qquad Ross Greer\\[2pt]
University of California, Merced
}

\begin{document}
\newsavebox{\figbox}
\newlength{\gw}
\newcommand{\rowlab}[2]{\parbox[b][\ht\figbox][s]{1.1em}{\centering\vfill\rotatebox{90}{\small\textbf{#1}}\vfill\vfill\rotatebox{90}{\small\textbf{#2}}\vfill}}
\twocolumn[{%
\renewcommand\twocolumn[1][]{#1}%
\maketitle
\vspace{-1em}
\begin{center}
\centering
\setlength{\tabcolsep}{1pt}
\renewcommand{\arraystretch}{1}
\setlength{\gw}{\dimexpr(\textwidth-1.1em-8pt)/2\relax}
\sbox{\figbox}{\includegraphics[width=\gw]{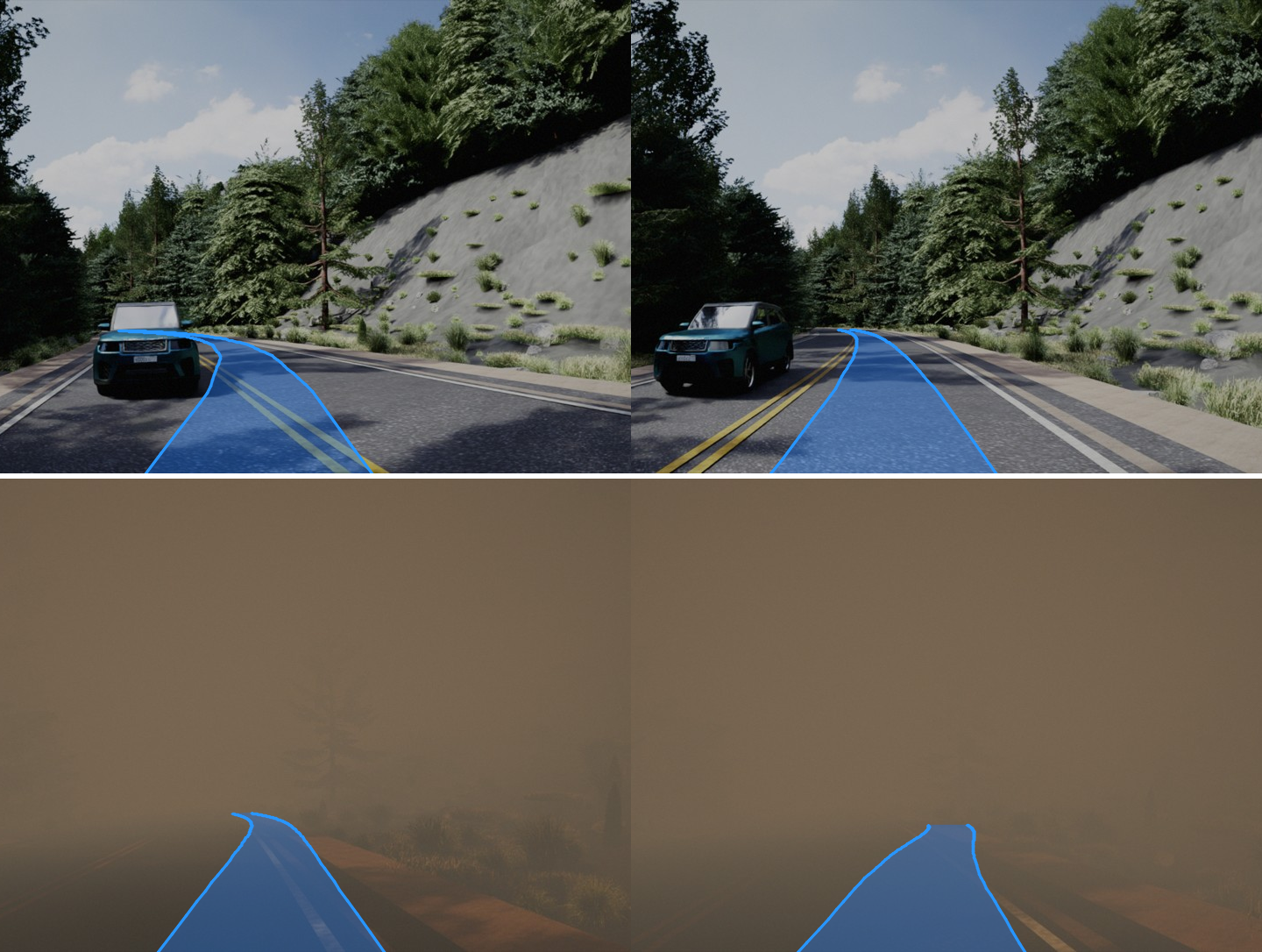}}
\begin{tabular}{@{}c@{\hspace{2pt}}c@{\hspace{6pt}}c@{}}
 & \parbox{\gw}{\centering{\small\textbf{NVIDIA Isaac Sim}}\\[1pt]\makebox[0.5\gw]{\scriptsize Plain Alpamayo}\makebox[0.5\gw]{\scriptsize With LPP}} & {\small\textbf{NVIDIA Cosmos-Transfer~2.5}} \\[2pt]
 \rowlab{Clear}{Smoke} & \usebox{\figbox} & \includegraphics[height=\ht\figbox]{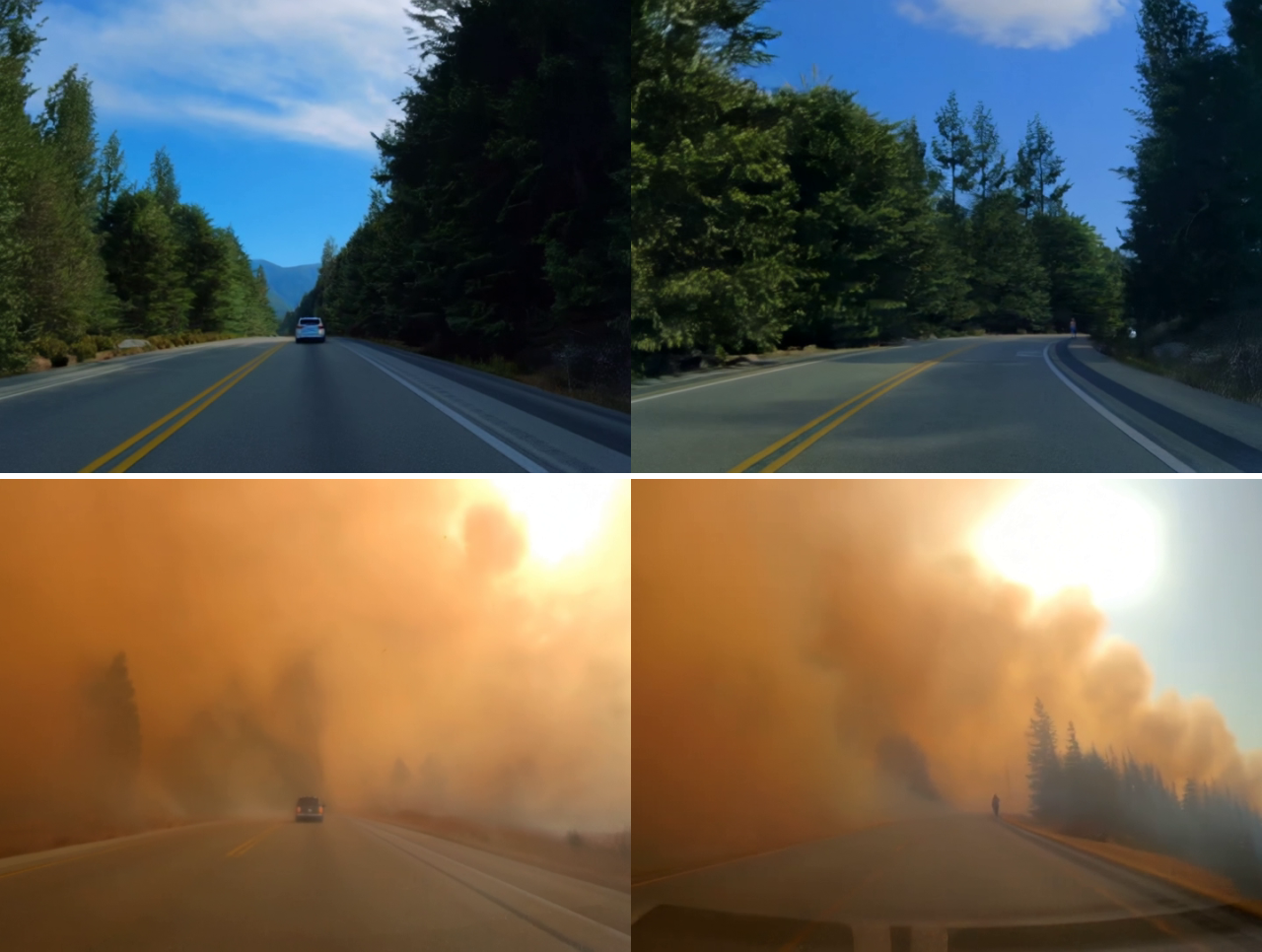}
\end{tabular}

\captionsetup{hypcap=false}
\captionof{figure}{
\textbf{Our Isaac Sim--Cosmos wildfire-smoke benchmark.}
Left: Alpamayo~1.5 trajectories with and without Lane-Probe Pull (LPP) in clear air and simulated smoke. Right: paired clear and smoke views generated with Cosmos-Transfer~2.5.}
\label{fig:overview}
\end{center}%
}]

\begin{abstract}
Real-world driving data in wildfire smoke are scarce, and testing in these conditions puts drivers at risk. We introduce a closed-loop benchmark in NVIDIA Isaac Sim that pairs clear air with simulated smoke across 18 driving scenarios. These include sharp curves, stalled vehicles, oncoming traffic, and pedestrians. We also generate paired videos with Cosmos-Transfer~2.5.
We evaluate seven open driving models and openpilot. Six of the eight systems have a lower Driving Score under smoke, but several failures occur even in clear air. For example, ReCogDrive comes to a near stop without a collision in all 54 clear runs, illustrating how collision counts can conceal premature stalling.
To test whether lane information in frozen model representations can improve predicted trajectories, we introduce Lane-Probe Pull (LPP). LPP estimates lateral offset and heading error from hidden states and uses them to correct trajectory curvature. Across 17 scenarios, LPP reduces mean lateral drift for Alpamayo~1.5 by 85.7\% in clear air and 83.5\% under smoke. For Alpamayo~2 Edge under smoke, drift falls by 62.5\%, yet runs with collisions increase from 8 to 24 out of 51. Better lane centering can therefore coincide with more collisions.
Code, simulation environments, and a four-camera dataset of 80 driving scenes in clear air and simulated smoke are available at \url{https://github.com/Mi3-Lab/driving-through-weather}.
\end{abstract}

\section{Introduction}
\label{sec:introduction}
Advances in visual perception, reasoning, and trajectory planning~\cite{curse_of_rarity} have improved the ability of autonomous driving systems to navigate complex traffic environments. Extending these capabilities to rare, safety-critical conditions requires understanding not only how driving behavior changes, but also why those changes occur. Wildfire smoke presents a particularly challenging setting: during emergencies such as the 2018 Camp Fire~\cite{nist_campfire} and the January 2025 Los Angeles wildfires~\cite{la_fires_2025,la_smoke_2025}, dense, drifting smoke severely reduced visibility along evacuation routes, even in areas far from active flames. Its changing density and distribution can obscure road boundaries and other road users, creating conditions that are both poorly represented in existing datasets and difficult to reproduce safely through physical testing. Simulation lets us study these conditions systematically. When a model collides less often under smoke, does it adapt to reduced visibility, or does it stall before reaching hazards even in clear air?

Recent safety investigations underscore the importance of understanding driving behavior when visual evidence becomes unreliable. The National Highway Traffic Safety Administration (NHTSA) has investigated reduced-visibility crashes involving Tesla's Full Self-Driving (Supervised) system, including incidents involving sun glare, fog, and airborne dust~\cite{nhtsa2024fsd,nhtsa2026fsd}. At the same time, advances in vision-language-action (VLA) models have enabled driving systems to combine visual observations and semantic reasoning with trajectory generation~\cite{alpamayo_r1,qwendrive,recogdrive,autovla,orion,simlingo}, while physics-based simulators and generative world models offer increasingly flexible environments for evaluating their behavior~\cite{carla,yang2023unisim,gao2024vista,cosmos_wfm}. In combination, these advances enable controlled evaluation of driving behavior under reduced visibility, allowing researchers to examine not only predicted actions but also their consequences in closed-loop execution.

Existing evaluations provide important insights into driving performance, but they do not always explain \textbf{why} a system succeeds or fails. Studies of adverse-weather perception and vision-language reasoning~\cite{shriram2025towards} examine how degraded visual information affects scene understanding and predicted actions~\cite{seeing_through_fog,drivebench,priyadershi2026lostinfog}. Closed-loop benchmarks extend these assessments by measuring the consequences of decisions in interactive environments~\cite{bench2drive,bench2drive_vl,fail2drive}. However, the resulting outcomes may reflect the driving policy, trajectory execution, or the simulated environment. Recent work has shown that evaluation metrics and controller configurations can themselves distort assessments of driving behavior~\cite{comfortably_stuck}. Distinguishing these sources of failure is therefore essential for determining whether changes in closed-loop performance arise from reduced visibility, preexisting policy weaknesses, or evaluation artifacts.

We investigate this problem through a controlled, closed-loop evaluation framework for autonomous driving under wildfire smoke. The framework includes 18 driving scenarios in NVIDIA Isaac Sim with paired clear and smoke conditions with controlled visibility (Fig.~\ref{fig:overview}), spanning unobstructed roads, sharp curves, stalled vehicles, oncoming traffic, and pedestrians. The primary cross-model comparison uses all 18 scenarios shared across all evaluated systems, while additional diagnostic experiments use scenario-specific subsets. We evaluate seven open driving models and openpilot~\cite{openpilot}, first establishing their behavior in clear conditions before examining how their decisions change as visibility deteriorates. Beyond measuring collisions, route progress, and lane keeping, we validate model inference and trajectory execution, and perform controlled interventions to investigate the origins of observed failures.

Our experiments expose failures that conventional performance metrics can obscure. For example, ReCogDrive~\cite{recogdrive} slows to a near stop without a recorded collision in all 54 evaluated clear-weather runs, illustrating how low collision rates can reflect premature stalling rather than safe driving. Such behavior is especially concerning during wildfire evacuations, where unnecessary stopping could delay escape. Alpamayo 1.5 exhibits a different failure: when a stopped vehicle is suddenly revealed, it acknowledges the obstacle in its generated reasoning yet steers into the opposing lane in all four tested trials rather than stopping behind it. These cases show why collision avoidance, hazard recognition, and reduced speed must be interpreted in the context of the behavior that produced them.

The lane-keeping failures raise another question: whether the information needed to remain in a lane is missing from a model's representations or is not adequately reflected in its predicted trajectory. To investigate this, we propose \textbf{Lane-Probe Pull (LPP)}, which estimates lane-relative offset and heading error \cite{greer2021trajectory} from frozen driving-model representations and uses these estimates to correct predicted trajectory curvature.
Our main contributions are:
\begin{itemize}
    \item \textbf{A reproducible wildfire-smoke driving benchmark.} We construct 18 paired clear/smoke driving scenarios in NVIDIA Isaac Sim, with planned route lengths of
265--425\,m (5.2\,km combined), complemented by paired generative videos using Cosmos-Transfer 2.5, with scenario configurations and evaluation code for reproducible testing. We also release a four-camera dataset of 80 clear and smoke driving scenes (Sec.~\ref{sec:dataset}).

    \item \textbf{Closed-loop failure diagnosis under reduced visibility.} We combine paired clear/smoke evaluations, execution checks, and targeted interventions to examine whether observed failures arise from degraded visibility, preexisting policy behavior, or the evaluation pipeline.

    \item \textbf{Representation-guided trajectory correction.}
We investigate whether features from frozen driving
models can support lateral trajectory correction.
For Alpamayo 1.5, LPP substantially reduces lane
drift in the evaluated scenarios. Exploratory cross-model interventions further show that reducing lateral error can leave collision outcomes unchanged or worsen them, indicating that lane centering alone is not a reliable surrogate for safe driving.
\end{itemize}

	\section{Related Work}
\label{sec:related}

\noindent\textbf{Driving under degraded visibility.}
Reduced visibility has long been studied through fog-distance estimation and multimodal perception under adverse weather~\cite{hautiere,seeing_through_fog}. Prior work has also simulated fog in camera and LiDAR data~\cite{sakaridis_foggy,hahner_fog}, while ACDC pairs real adverse-condition images with clear-weather views~\cite{acdc}. More recent benchmarks examine how visual degradation affects driving-related vision-language reasoning and whether models remain reliable when observations are corrupted~\cite{drivebench,reliable_vlm_ad,obsdrivebench2026}. Lost in Fog shows that visual perturbations can alter both Alpamayo R1's reasoning and predicted trajectories~\cite{priyadershi2026lostinfog}. These studies primarily characterize perception, reasoning, or open-loop predictions. Our evaluation instead examines how driving behavior evolves across successive closed-loop decisions under controlled, smoke-like visibility loss.

\noindent\textbf{Driving VLAs and closed-loop evaluation.}
Driving VLAs are developed and evaluated under different data distributions and simulation protocols. ReCogDrive reports performance on NAVSIM~\cite{recogdrive,navsim}, while Qwen-Drive and AutoVLA also report closed-loop evaluations in AlpaSim and CARLA, respectively~\cite{qwendrive,autovla}. Alpamayo is evaluated through the AlpaSim ecosystem~\cite{alpamayo_r1,alpamayo15_card}, whereas SimLingo and ORION report interactive driving results in CARLA and Bench2Drive~\cite{simlingo,orion,bench2drive}. Other benchmarks examine vision-language driving capabilities, generalization, and the relationship between open-loop understanding and closed-loop execution~\cite{bench2drive_vl,bench2advlm,fail2drive,xu2026drivehierarchy}. Differences in training environments, model interfaces, and evaluation protocols complicate direct comparisons across these systems. We evaluate the selected policies in a common physics-based environment, NVIDIA Isaac Sim, while checking the inference and execution components that can affect their observed behavior.

\noindent\textbf{Closed-loop failure mechanisms and interventions.}
Small planning errors can accumulate when driving models encounter states outside their training trajectories~\cite{dagger,road,rog_dagger}, while dependencies on ego-motion history and learned shortcuts can further influence driving decisions~\cite{codevilla_inertia,copycat,ego_status,hidden_biases}. Evaluation itself introduces additional complications. Comfortably Stuck shows how controller configurations and metrics can distort measured performance~\cite{comfortably_stuck}, and LaPla reports AutoVLA stalling during AlpaSim evaluation~\cite{lapla}. Closely related to our intervention, Cercola et al.~\cite{perceives_not_brake} show that obstacle information can be recovered from frozen Alpamayo representations even when the predicted trajectory does not respond with sufficient braking. They use hazard-conditioned guidance during trajectory generation to improve the longitudinal response. Other work has explored inference-time steering, instructed guidance~\cite{roy2025doscenes, bossen2025can}, and corrections to pretrained driving policies~\cite{attention_steering_vla,clear_rl,truck_vla}, with related representation-based corrections studied in robotic manipulation~\cite{probeact}. LPP instead estimates lane-relative offset and heading from hidden representations and corrects trajectory curvature after generation, focusing on lateral planning rather than braking.

\section{Benchmark and Evaluation Framework}
\label{sec:benchmark}

We evaluate driving models under matched clear and smoke conditions in NVIDIA Isaac Sim. By preserving the underlying driving scenario while varying visibility, we can compare changes in policy behavior against a clear-weather baseline. We complement these comparisons with checks of model inference, trajectory execution, and simulator consistency.

We use Isaac Sim because it provides direct control over visibility conditions and access to simulator ground truth, enabling controlled comparisons of driving behavior. First, it renders per-pixel depth, so smoke can thicken with distance and follow the exponential visibility model for a chosen visibility range. Second, we control the placement and timing of smoke while keeping road geometry, actor configurations, initial conditions, and random seeds matched between clear and smoke runs. Third, simulator ground truth provides road and lane geometry as well as actor states, allowing collisions, lane offset, and route progress to be measured directly rather than estimated from visual observations. Fourth, evaluation is closed-loop, meaning each model's actions affect subsequent vehicle states and observations. This allows planning errors and missed braking decisions to influence later behavior rather than remaining isolated predictions on recorded footage.

\subsection{Scenario Design and Paired Conditions}
\label{sec:scenario_design}

We construct a mountain-highway environment using terrain derived from USGS data and roads from OpenStreetMap. The benchmark contains 18 scripted scenarios spanning unobstructed roads, sharp curves, stalled vehicles, oncoming traffic, and pedestrians. Each scenario is rendered in clear air and under smoke, with matching road geometry, actor configurations, initial conditions, and random seeds. Smoke conditions include textured smoke throughout the scene, patchier smoke, localized smoke banks (regions of dense smoke encountered after clear-air driving), and progressively decreasing visibility.

To ensure consistent scenario coverage across models, the main cross-model comparison uses 18 scenarios with three independent runs per scenario and visibility condition (different random seeds), yielding 54 runs per model and condition (Table~\ref{tab:rank}). The LPP comparisons use 17 scenarios with three independent runs per scenario and visibility condition (different random seeds), yielding 51 runs per model and condition (Table~\ref{tab:drift_summary}).

\subsection{Dataset}
\label{sec:dataset}
We release 80 driving scenes spanning mountain highways,
urban roads, and diverse road environments, with each
scene rendered in clear air and smoke using four cameras.
The dataset contains 880 clips, 3,520 camera videos,
and approximately 708k images (4.9\,h of four-camera
footage). Smoke visibility ranges from 12 to 600\,m
across varying densities and spatial patterns.
Most scenes also include depth, smoke transmission,
and ego trajectories.

\subsection{Smoke Rendering and Visibility Calibration}
\label{sec:smoke_calibration}

Isaac Sim provides per-pixel depth, allowing smoke attenuation to vary with viewing distance.
We model this attenuation using the Beer--Lambert law, an established model used in atmospheric optics, computer vision, and fire-smoke modeling~\cite{narasimhan2002vision,mcgrattan2007fds}.
We define nominal visibility as the distance at which light transmission falls to 2\% under uniform smoke:
\begin{equation}
    T(d) = e^{-\beta d}, \qquad
    V_{0.02} = \frac{\ln 50}{\beta}
    \approx \frac{3.91}{\beta},
    \label{eq:smoke_visibility}
\end{equation}
where \(T(d)\) is the fraction of light transmitted over distance \(d\), and \(\beta\) controls the strength of attenuation. For each scenario, we select a target visibility and compute the corresponding extinction coefficient using
\(\beta = 3.91/V_{0.02}\).
These values are simulation settings rather than measurements from real wildfires.

We use nominal visibility values of 40\,m in fog-like
scenes, 50\,m in patchy scenes, 35\,m at the end of
a 9\,s ramp in gradual scenes, and 40--60\,m inside
localized smoke banks. During benchmark runs, smoke
density varies across space and time, so actual
visibility can differ from these nominal values.

We evaluate the smoke rendering using gray targets placed at four distances (10, 20, 40, and 60\,m) under four visibility settings (25, 40, 80, and 120\,m), giving 16 test combinations. With smoke density held uniform, measured light transmission agrees with the expected values to within 1\% across all 16 tests. When smoke density varies, as in our benchmark, visibility estimated from target measurements ranges from 0.42 to 1.44 times the selected setting. Across 378 smoke runs, the median recorded visibility for each scene is within approximately 20\% of its target, although individual measurements vary from approximately 0.6 to 2 times that value. For scenes where the vehicle enters smoke after traveling through clear air, we use the lowest visibility recorded in each run to calculate the median. Bright surfaces show less attenuation than predicted, so these tests demonstrate control over simulated visibility rather than an exact reproduction of real wildfire smoke.

\noindent\textbf{Smoke validity.} Collecting repeatable driving evaluations in real wildfire smoke presents substantial safety and logistical challenges. We therefore use calibrated, depth-based attenuation to simulate reduced visibility under controlled conditions. This provides a visibility stress test rather than a physically validated reproduction of wildfire-smoke appearance or optical properties.

\subsection{Driving Models and Closed-Loop Execution}
\label{sec:closed_loop_protocol}

We evaluate seven open driving models: Alpamayo~1.5, Alpamayo~2 Edge~\cite{alpamayo2edge}, ORION, SimLingo, Qwen-Drive, ReCogDrive, and AutoVLA. We include openpilot as a non-VLA, camera-based reference. Four synchronized cameras reproduce Alpamayo's input-view configuration, with observations adapted to the requirements of the other models; Alpamayo~2 Edge uses its own six-camera configuration and route navigation text, with the public weights revision of 6 November 2026.

At each policy update, each model receives its required camera observations and, where applicable, ego-motion history, and produces a driving plan through its model-specific interface. A model-predictive controller (MPC) tracks the plan using a kinematic ego-vehicle model, with control updates at 10\,Hz. After execution, the simulator renders the next observations from the updated vehicle pose.

Because the evaluated models were developed for
different environments and action interfaces, we
check model inference and trajectory execution before
comparing their closed-loop behavior. The resulting
performance reflects each model integrated with our
shared vehicle dynamics and tracking controller,
rather than performance under its original evaluation
protocol.

\subsection{Evaluation Metrics}
\label{sec:evaluation_metrics}

We evaluate collisions, route progress, and lateral lane drift. For run $i$, let $r_i$ denote the maximum progress projected along the road centreline within the first 30\,s and before the first collision, $R_i$ the prescribed route length, and $c_i\in\{0,1\}$ indicate whether a collision occurred. Let $e_{it}$ be the signed lateral displacement from the lane centre at time $t$. We define the corresponding per-run metrics as follows:
\begin{equation}
\begin{aligned}
    P_i &= \min\left(\frac{r_i}{R_i},1\right),
    & C_i &= 1-c_i,\\
    D_i &= \frac{1}{|\mathcal{T}_i^{14}|}
    \sum_{t\in\mathcal{T}_i^{14}} |e_{it}|,
\end{aligned}
\label{eq:driving_metrics}
\end{equation}
where $\mathcal{T}_i^{14}$ contains the recorded samples from the first 14\,s. Progress is evaluated over the first 30\,s, while lateral drift is averaged over this fixed 14\,s window. Runs may terminate early due to road departure, prolonged
stopping, route completion, or collision with another road
user. Runs that terminate earlier are evaluated using their available samples, without padding.

We additionally define a combined Driving Score to summarize performance across multiple metrics. Similar in form to the CARLA Leaderboard's scoring approach~\cite{carla_leaderboard}, our formulation combines route progress with penalties for collisions and lane departures. Unlike CARLA, any collision results in a score of zero, while lane keeping is measured by the fraction of recorded samples within the lane boundaries.
Let $\mathcal{T}_i$ denote all recorded samples in run $i$, and define the in-lane fraction
\begin{equation}
    L_i = \frac{1}{|\mathcal{T}_i|}
    \sum_{t\in\mathcal{T}_i}
    \mathbf{1}\left(|e_{it}|\leq 0.825\,\mathrm{m}\right).
\end{equation}
The 0.825\,m threshold is half the difference between the 3.6\,m lane width and the 1.95\,m vehicle width, corresponding to the lateral clearance for a lane-aligned vehicle. We compute
\begin{equation}
    \mathrm{DS} =
    \frac{1}{N}\sum_{i=1}^{N} C_iP_iL_i,
    \label{eq:driving_score}
\end{equation}
where $N$ is the number of evaluated runs.

We retain the individual metrics because collision-free runs can result from premature stopping, while obstacle-avoidance maneuvers may temporarily increase lane deviation. The combined score is therefore used only as a summary of performance, not as a complete measure of driving safety or a directly comparable score to other benchmarks.

\subsection{Failure Diagnosis}
\label{sec:failure_diagnosis}

Unexpected driving behavior is investigated by comparing
model outputs with reference implementations, replaying
saved inputs to check consistency, and testing alternative
controllers and reference benchmarks where available.
Matched clear and smoke runs help identify preexisting
failures. Further diagnosis involves changing one input
or controller component at a time. Cases were selected
based on their relevance and available model access,
so conclusions are limited to the tested failures.

\section{Results}
\label{sec:results}

\begin{table*}[!t]
\centering\footnotesize
\setlength{\tabcolsep}{5pt}
\renewcommand{\arraystretch}{1.12}

\resizebox{\textwidth}{!}{%
\begin{tabular}{@{}llllrrrrrr@{}}
\toprule
\multicolumn{10}{@{}c@{}}{\textbf{Closed-loop evaluation in Isaac Sim}} \\
\midrule
& & & &
\multicolumn{3}{c}{Clear to smoke} &
\multicolumn{3}{c}{Driving score $\uparrow$} \\
\cmidrule(lr){5-7}
\cmidrule(l){8-10}

Model &
Venue / Source &
Policy formulation &
Training data &
Progress $\uparrow$ &
\shortstack{Collision runs $\downarrow$\\Clear $\rightarrow$ Smoke} &
\shortstack{Lane drift\\$\downarrow$} &
Clear &
Smoke &
Change \\
\midrule

openpilot*~\cite{openpilot}
  & comma.ai & Waypoints & -
  & $-24\%$ & $20\rightarrow29$ & $+1045\%$
  & \textbf{57.8\%} & 33.2\% & $-43\%$ \\

Alpamayo~2 Edge (2B)~\cite{alpamayo2edge}
  & NVIDIA & Diffusion / flow & Real-world
  & $+4\%$ & $7\rightarrow8$ & $\mathbf{-22\%}$
  & 57.0\% & \textbf{74.5\%} & $\mathbf{+31\%}$ \\

ORION~\cite{orion}
  & ICCV '25 & Waypoints & CARLA
  & $-6\%$ & $\mathbf{0\rightarrow0}$ & $+28\%$
  & 55.5\% & 51.3\% & $-8\%$ \\

SimLingo (1B)~\cite{simlingo}
  & CVPR '25 & Waypoints & CARLA
  & $0\%$ & $30\rightarrow30$ & $+76\%$
  & 44.2\% & 43.2\% & $-2\%$ \\

Alpamayo~1.5 (10B)~\cite{alpamayo_r1}
  & NVIDIA & Diffusion / flow & Real-world
  & $-12\%$ & $2\rightarrow1$ & $+16\%$
  & 40.5\% & 33.2\% & $-18\%$ \\

ReCogDrive (2B)~\cite{recogdrive}
  & ICLR '26 & Diffusion / flow & Real-world
  & $\mathbf{+6\%}$ & $0\rightarrow4$ & $+85\%$
  & 10.3\% & 9.1\% & $-11\%$ \\

AutoVLA (3B)~\cite{autovla}
  & NeurIPS '25 & Action tokens & Not stated
  & $-24\%$ & $12\rightarrow22$ & $+15\%$
  & 10.2\% & 8.1\% & $-20\%$ \\

Qwen-Drive (4B)~\cite{qwendrive}
  & arXiv '26 & Diffusion / flow & Real-world
  & $-21\%$ & $4\rightarrow2$ & $+7\%$
  & 10.0\% & 12.0\% & $+20\%$ \\

\bottomrule
\end{tabular}%
}
\caption{\textbf{Closed-loop performance in clear air and simulated smoke.}
Systems are ranked by clear-air Driving Score. Each system runs on 18 scenarios with three matched seeds per scenario (54 runs per condition).
Changes in progress, lane drift, and Driving Score are relative to clear air. Small baseline drift can produce large percentage changes.
Bold marks the best value in each metric column. For collision runs (clear $\rightarrow$ smoke), bold marks the system with the fewest collision runs in both conditions. The asterisk identifies the non-VLA baseline.}
\label{tab:rank}
\end{table*}

\subsection{Clear vs. Smoke Performance}
\label{sec:clear_smoke}

We first compare the eight driving systems on matched clear and smoke scenarios. The main evaluation uses 18 scenarios with three independent runs per scenario and visibility condition, yielding 54 runs per model and condition. We report collisions, route progress, and lane drift separately, alongside the combined Driving Score.

Smoke generally degrades driving performance, but the effects
differ considerably across models. Averaged over the eight
systems in Table~\ref{tab:rank}, the mean Driving Score decreases
from 35.7\% in clear conditions to 33.1\% under smoke, a relative
decrease of 7.3\%. Six of the eight systems score lower under
smoke, with Qwen-Drive and Alpamayo~2 Edge being the exceptions.
Mean route progress decreases from 73.2\% to 66.0\%, mean lane
drift increases from 1.19 to 1.72\,m, and the fraction of
collision-free runs changes from 82.6\% to 77.8\%.
Alpamayo~2 Edge scores higher in smoke (74.5\%) than in clear
conditions (57.0\%), mainly because it stays within its lane
more often (in-lane share 0.66 in clear conditions, 0.86 in
smoke); we do not have an explanation for this difference.

These aggregate changes conceal important differences. ORION maintains a relatively high Driving Score, whereas Qwen-Drive and ReCogDrive achieve few collisions partly because they cover only a fraction of the prescribed route (47–60\% and 33–35\%, respectively). SimLingo maintains route progress but frequently collides with obstacles. Relative changes in lane drift can also be large when the clear-condition baseline is small. Low collision counts, high progress, and accurate lane keeping therefore describe different aspects of driving performance and should not be treated as interchangeable measures of robustness.

\noindent\textbf{Diagnosing slowdown: planning versus execution.}
To determine whether the smoke-associated slowdown arises from predicted motion or trajectory tracking, we compare Alpamayo 1.5's planned and executed trajectories across 54 paired clear/smoke runs. We find that the model plans to drive 2.6--3.0 m/s slower under smoke before reaching a hazard, while trajectory tracking contributes only an additional 0.025 m/s reduction. The vehicle stops within 30 s in all 54 smoke runs and 42 of 54 clear runs, with median stopping time shifting from 14.6 s in clear conditions to 11.7 s under smoke. Thus, the slowdown is primarily expressed in the model's plans rather than introduced by the tracking controller. This identifies where the slowdown arises, but not why the model slows or whether its response is appropriate for reduced visibility.

\subsection{Failures Already Present in Clear Conditions}
\label{sec:clear_weather_failures}

Several models exhibit substantial failures on unobstructed roads even without smoke.

ReCogDrive provides a particularly clear example. Across 54 clear-weather runs, the vehicle decelerates from approximately 20.1\,m/s to below 0.1\,m/s within 8.0--9.9\,s, without a recorded collision. It remains nearly stationary for at least another 8\,s. Under smoke, 41 of 54 runs drop below 0.1\,m/s, and 40 of 54 remain stopped for at least 8\,s. Although this behavior produces few collisions, it is already present in clear conditions and cannot be interpreted as evidence of visibility-aware caution.

Qwen-Drive exhibits a related but distinct problem. Its speed fluctuates on unobstructed roads, and replacing its ego-speed history with a constant-speed input restores speed in all 10 tested slowdown steps while leaving the camera observations unchanged. This intervention indicates that the model's use of motion history contributes to the slowdown. These findings show why evaluating smoke performance without first examining clear-weather driving can lead to misleading interpretations of a model's behavior.

\noindent\textbf{Stalling and lateral drift.} On an unobstructed road, we examine lane drift and route progress separately, using an idealized reference driver that follows the lane centre at the initial speed $v_0$ and completes the route within 30\,s. In clear conditions, mean lateral drift is 0.15--0.35\,m for SimLingo, openpilot, and ORION; 0.9 and 1.3\,m for ReCogDrive and Alpamayo, respectively; and 3.3 and 4.2\,m for Qwen-Drive and AutoVLA, respectively. At 30\,s, Qwen-Drive and ReCogDrive have covered only about 20\% and 22\% of the route, compared with 44\% for ORION, 64\% for AutoVLA, 78\% for Alpamayo, and approximately 100\% for SimLingo and openpilot. These results illustrate distinct failure modes: ReCogDrive maintains relatively low lateral drift but stalls, whereas AutoVLA exhibits substantial drift and incomplete progress.

For scenarios with a stalled vehicle blocking the lane, we report behavioral outcomes rather than assuming a single ideal trajectory. In clear conditions, Alpamayo stops behind the vehicle in 44\% of runs, SimLingo and openpilot collide with it in 94--100\% of runs, and ReCogDrive stalls far from the obstruction in every run.

\noindent\textbf{How smoke changes observed failures.} On the unobstructed road, mean lateral drift increases from 4.2 to 9.2\,m for AutoVLA and from 3.3 to 5.0\,m for Qwen-Drive, compared with 1.3 to 1.5\,m for Alpamayo (three runs per scenario and condition).

In stalled-vehicle scenarios, the fraction of runs in which
Alpamayo passes through the opposing lane decreases from
22\% to 0\% under smoke, while the fraction in which it
stalls far from the obstruction increases from 22\% to 44\%.
Stops behind the vehicle remain near 40\%. The reduction
in opposing-lane passes therefore does not, by itself,
establish a safer response to the obstruction.

SimLingo and openpilot complete the unobstructed route while maintaining their lane, yet collide with the stalled vehicle in 94--100\% of clear-condition runs. Under smoke, SimLingo shows little change in this failure mode. For openpilot, collisions with the stalled vehicle decrease to 33\% of runs, but another 44\% leave the road. These findings illustrate how reduced visibility can alter the type of failure without necessarily producing an appropriate hazard response.

\subsection{Hazard Recognition Does Not Ensure Safe Action}
\label{sec:hazard_action}

We next examine whether driving models respond appropriately when an obstacle becomes visible. In a sudden-reveal scenario, a lead vehicle moves aside and exposes a stopped car in the ego vehicle's lane. Alpamayo~1.5 acknowledges the stopped vehicle in its generated reasoning but steers into the opposing lane rather than stopping behind it. This maneuver occurs in all four evaluated trials; one results in a collision with oncoming traffic. A controlled lateral intervention eliminates the maneuver in the tested setting, providing evidence that the lateral trajectory contributes to the unsafe response.

We further examine braking behavior across six stalled-vehicle scenarios. Alpamayo's median braking onset shifts from 88\,m before the stopped car in clear conditions to 125\,m under smoke. This exceeds the 35--60\,m nominal visibility range, so the earlier onset alone does not establish an obstacle-triggered response. In contrast, SimLingo's median onset shifts from 45\,m to 28\,m, with braking occurring less frequently. Openpilot does not brake in the evaluated smoke runs. Overall, we find no consistent shift toward earlier braking under smoke, although low approach speeds complicate comparisons for some models.

\begin{table*}[t]
\centering
\footnotesize
\setlength{\tabcolsep}{4pt}
\renewcommand{\arraystretch}{1.08}

\begin{tabular}{@{}lrrrrrrrrr@{}}
\toprule
\multicolumn{10}{c}{\textbf{Clear conditions}} \\
\midrule
&
\multicolumn{3}{c}{Lane drift $\downarrow$ (m)} &
\multicolumn{3}{c}{Progress $\uparrow$ (\%)} &
\multicolumn{3}{c}{Collision runs $\downarrow$} \\
\cmidrule(lr){2-4}
\cmidrule(lr){5-7}
\cmidrule(l){8-10}
Model & Before & After & Change
      & Before & After & Change
      & Before & After & Change \\
\midrule

Alpamayo~1.5
& 1.20 & 0.17 & $\mathbf{-85.7\%}$
& 82.0\% & 87.3\% & $+6.5\%$
& 2/51 & \textbf{0/51} & $\mathbf{-2}$ \\

AutoVLA
& 4.56 & 1.06 & $-76.7\%$
& 58.3\% & 85.6\% & $\mathbf{+46.8\%}$
& 12/51 & 18/51 & $+6$ \\

ReCogDrive
& 1.36 & 0.50 & $-63.2\%$
& 32.9\% & 33.6\% & $+2.0\%$
& \textbf{0/51} & \textbf{0/51} & $0$ \\

Qwen-Drive
& 1.32 & 0.58 & $-55.7\%$
& 60.4\% & 63.6\% & $+5.4\%$
& 4/51 & 9/51 & $+5$ \\

SimLingo
& \textbf{0.14} & 0.12 & $-14.4\%$
& \textbf{97.9\%} & \textbf{97.9\%} & $0.0\%$
& 27/51 & 27/51 & $0$ \\

\midrule

ORION
& 0.34 & 0.15 & $-55.2\%$
& 63.6\% & 64.3\% & $+1.0\%$
& \textbf{0/51} & \textbf{0/51} & $0$ \\

Alpamayo~2 Edge
& 0.48 & \textbf{0.10} & $-79.4\%$
& 93.9\% & 96.1\% & $+2.4\%$
& 7/51 & 12/51 & $+5$ \\

openpilot*
& 0.19 & \multicolumn{2}{c}{N/A}
& 97.3\% & \multicolumn{2}{c}{N/A}
& 17/42 & \multicolumn{2}{c}{N/A} \\

\midrule
\multicolumn{10}{c}{\textbf{Smoke conditions}} \\
\midrule
&
\multicolumn{3}{c}{Lane drift $\downarrow$ (m)} &
\multicolumn{3}{c}{Progress $\uparrow$ (\%)} &
\multicolumn{3}{c}{Collision runs $\downarrow$} \\
\cmidrule(lr){2-4}
\cmidrule(lr){5-7}
\cmidrule(l){8-10}
Model & Before & After & Change
      & Before & After & Change
      & Before & After & Change \\
\midrule

Alpamayo~1.5
& 1.36 & 0.23 & $\mathbf{-83.5\%}$
& 71.1\% & 83.9\% & $+17.9\%$
& 1/51 & \textbf{1/51} & $0$ \\

AutoVLA
& 5.21 & 2.29 & $-56.1\%$
& 43.2\% & 70.8\% & $\mathbf{+63.9\%}$
& 21/51 & 13/51 & $\mathbf{-8}$ \\

ReCogDrive
& 2.42 & 1.57 & $-35.3\%$
& 35.0\% & 35.2\% & $+0.5\%$
& 4/51 & 11/51 & $+7$ \\

Qwen-Drive
& 1.42 & 3.32 & $+133.9\%$
& 46.7\% & 42.7\% & $-8.5\%$
& \textbf{0/51} & 30/51 & $+30$ \\

SimLingo
& \textbf{0.26} & 0.20 & $-22.1\%$
& \textbf{98.0\%} & \textbf{98.0\%} & $0.0\%$
& 27/51 & 26/51 & $-1$ \\

\midrule

ORION
& 0.45 & 0.32 & $-28.6\%$
& 60.0\% & 60.4\% & $+0.6\%$
& \textbf{0/51} & 5/51 & $+5$ \\

Alpamayo~2 Edge
& 0.41 & \textbf{0.15} & $-62.5\%$
& 97.5\% & 97.6\% & $+0.1\%$
& 8/51 & 24/51 & $+16$ \\

openpilot*
& 2.18 & \multicolumn{2}{c}{N/A}
& 76.1\% & \multicolumn{2}{c}{N/A}
& 22/42 & \multicolumn{2}{c}{N/A} \\

\bottomrule
\end{tabular}

\caption{\textbf{Effect of Lane-Probe Pull (LPP) on lane drift, route progress, and collisions.}
Before and After denote runs without and with LPP, respectively. Each model is evaluated on 17 scenarios with three matched seeds per scenario (51 runs per condition). The unmodified openpilot* reference covers 42 runs per condition.
Changes in drift (first 14\,s) and progress (first 30\,s) are relative percentages. Changes in collision runs are differences in counts.
Bold marks the best value in each metric column within each visibility condition, including ties.}
\label{tab:drift_summary}
\end{table*}

\subsection{Lane-Relative Trajectory Correction}
\label{sec:lane_correction}

In an open-loop displacement test on a single bend, shifting the ego vehicle laterally by 3\,m changes the predicted lateral position 30\,m ahead by at most 0.27\,m for Alpamayo and 0.06\,m for Qwen-Drive. These results suggest weak trajectory sensitivity to lateral position in the tested setting.

With LPP, Alpamayo~1.5's mean lane drift over the first 14\,s falls from 1.20 to 0.17\,m in clear air and from 1.36 to 0.23\,m under smoke (Table~\ref{tab:drift_summary}). Route progress increases in both conditions.

For Alpamayo~2 Edge, LPP reduces lane drift in all 17 scenarios in clear air and 16 of 17 under smoke. Mean drift decreases by 79.4\% and 62.5\%, respectively. Yet runs with collisions rise from 7/51 to 12/51 in clear air and from 8/51 to 24/51 under smoke. Most collisions are slow contacts (below 1.5\,m/s) with a stalled vehicle, late in the run, after the car stays in its lane.

\noindent\textbf{Lane-keeping diagnostics.}
The evaluated systems exhibit different lateral-control failures. Within the first 5\,s after takeover in clear conditions, the median maximum lateral offset is 0.15, 0.90, and 0.99\,m for openpilot, Alpamayo~1.5, and Qwen-Drive, respectively, on straight roads, increasing to 0.95, 5.08, and 2.66\,m on bends. AutoVLA exhibits growing heading error and leaves the road within 3--13\,s. Although the displacement test above indicates weak sensitivity to lateral position in the tested setting, a probe recovers Alpamayo's lane offset from its hidden representations to approximately 0.1\,m in a limited test. This does not imply that the model ignores all geometric errors: Alpamayo corrects small initial heading errors ($\pm1.5^\circ$ and $+3^\circ$), with no lane departures in 12 separate 8\,s trials.

\noindent\textbf{Lane-Probe Pull implementation.}
For Alpamayo~1.5, LPP estimates lateral offset $e$ and heading error $\psi$ using ridge regression on the mean image-token hidden states $\bar{x}$ from two layers. The probe is fitted on training-road frames with ground-truth lane-relative labels. At inference time, the estimated errors provide feedback to the planned curvature $\kappa_k$ at action step $k$, while the driving-model weights, predicted acceleration, and other outputs remain unchanged:
\begin{align}
    [\hat e,\hat\psi]
    &=\Theta^{\top}\bar{x}+b,
    \qquad
    \varphi=
    \bigg[
    \frac{\max(\hat e,0)}{2},
    \frac{\max(-\hat e,0)}{2},
    \frac{\hat\psi}{5^\circ}
    \bigg],
    \nonumber\\
    \kappa'_k
    &=\kappa_k+
    \sum_{j=0}^{5}B_j(u_k)\,\big(W\varphi\big)_j.
    \label{eq:lanefix}
\end{align}

Here, $\Theta$ and $b$ denote the learned ridge-regression
probe weights and bias, respectively. The $B_j$ are degree-5
Bernstein polynomials over the normalized plan horizon
$u_k\in[0,1]$, and $W\in\mathbb{R}^{6\times3}$ contains
18 fitted parameters. LPP uses no map, simulator state,
or actor information during driving.

\noindent\textbf{Cross-model failure cases.}
Several non-Alpamayo probes failed validation, so we treat these interventions as exploratory. In one clear-air test, LPP keeps AutoVLA on the road, but the vehicle then collides with a stalled car. SimLingo still collides on the left curve. Under smoke, ReCogDrive's drift decreases while runs with collisions rise from 4/51 to 11/51. For Qwen-Drive, drift increases and runs with collisions rise from 0/51 to 30/51. The audited Qwen-Drive collisions involve roadside trees and guardrails.

\noindent\textbf{Stopping is not route completion.}
Cercola et al.~\cite{perceives_not_brake} investigate the gap between hazard recognition and braking in Alpamayo using guidance that encourages a braking response. Our stalled-vehicle scenarios highlight a separate challenge: stopping behind an obstruction and safely continuing when the road permits require different behaviors \cite{tandon2026stopping}. The route extends 15\,m beyond the hazard, so even a safe stop behind a stalled vehicle earns only partial progress. A safe pass may require leaving the lane, which the lane-keeping metric penalizes. We did not evaluate braking guidance together with LPP or validate LPP for deliberate overtaking, and therefore make no claim that the correction enables safe passing.

\section{Summary and Conclusions}
\label{sec:conclusion}

 Using paired clear and smoke conditions, we find that reduced visibility generally decreases route progress and increases lateral drift, while the effects vary considerably across driving models. Clear-weather baselines reveal preexisting failures, including premature stalling that can resemble cautious driving under smoke. In a sudden-reveal scenario, Alpamayo~1.5 acknowledges a stopped vehicle in its generated reasoning but steers into the opposing lane in all four tested trials rather than stopping behind it. We also show that lane-relative information recovered from frozen model representations can substantially improve Alpamayo's lateral control through Lane-Probe Pull (LPP), although better lane keeping does not necessarily produce safer hazard responses. These findings emphasize the need to establish clear-weather baselines, examine failure mechanisms beyond aggregate performance metrics, and validate model inference, trajectory execution, and simulated visibility before attributing changes in driving behavior to reduced visibility.

\noindent\textbf{Limitations.}
Our evaluation uses US-50 mountain-highway scenarios with one lane per direction and a single ego-vehicle dynamics model, leaving multi-lane driving and deliberate lane changes untested. The sudden-reveal finding is based on one road position and four trials, limiting conclusions about its frequency. LPP does not account for driving intent and may suppress maneuvers requiring lane departures. Finally, our smoke rendering models controlled visibility attenuation rather than the full optical appearance of wildfire smoke. Although driving performance generally degrades under simulated smoke, these results do not establish robustness under real wildfire-smoke conditions.

\section*{Acknowledgments}
Research supported by the NVIDIA Academic Grant Program using the NVIDIA RTX PRO 6000 Blackwell Max-Q Workstation Edition.

\section*{LLM Usage Statement}
We used AI tools (ChatGPT, Claude) to assist with literature searches, code development, analysis, and manuscript editing. The research ideas and direction were developed by the authors. All AI-assisted work was reviewed and verified by the authors, who take full responsibility for the final text, code, results, and claims.

{
    \small
    \bibliographystyle{ieeenat_fullname}
    \bibliography{main}
}

\end{document}